\documentclass[10pt,twocolumn,letterpaper]{article}
\usepackage[margin=0.75in]{geometry}
\usepackage[T1]{fontenc}
\usepackage{lmodern}
\usepackage{microtype}
\usepackage{amsmath,amssymb}
\usepackage{graphicx}
\usepackage{booktabs}
\usepackage{xcolor}
\usepackage[numbers,sort&compress]{natbib}
\usepackage[colorlinks=true,linkcolor=blue!50!black,citecolor=blue!50!black,urlcolor=blue!50!black]{hyperref}
\usepackage{caption}
\usepackage{float}
\newcommand{\GapPlainNoXII}{$-$4.2}

\newcommand{\GapPlainNoXVI}{$-$2.8}

\newcommand{\SlopePlainNoHigh}{$-$0.29}

\newcommand{\GapPlainCapVIII}{$-$0.9}

\newcommand{\GapPlainCapXVI}{$-$9.9}

\newcommand{\CrashPlainCapXVI}{1.7}

\newcommand{\GapPlainMeaXII}{$-$2.3}

\newcommand{\SlopePlainMeaHigh}{$-$0.14}

\newcommand{\GapPlainLibII}{$-$1.0}

\newcommand{\GapPlainLibVIII}{$-$35.6}

\newcommand{\GapPlainLibXVI}{$-$41.2}

\newcommand{\CrashPlainLibVIII}{35.2}

\newcommand{\CrashPlainLibXVI}{33.6}

\newcommand{\SlopePlainLibLowAbs}{5.89}
\newcommand{\SlopePlainLibLowRange}{$-$6.59 to $-$5.44}

\newcommand{\MaxAbsPlainMea}{2.3}
\newcommand{\WorstLowPlainMea}{4.8}

\newcommand{\NTrainings}{222}
\newcommand{\TrainCoreHours}{35}
\newcommand{\TrainMinutesEach}{9}

\newcommand{\DwPlainMeaXII}{97.7}
\newcommand{\DwTrainMeaXII}{99.7}

\newcommand{\DwPlainLibXVI}{58.8}
\newcommand{\DwTrainLibXVI}{61.9}

\newcommand{\StdCapXII}{$-$4.7}
\newcommand{\FixCapXII}{$-$0.8}
\newcommand{\StdCapXVI}{$-$9.9}
\newcommand{\FixCapXVI}{$-$0.7}

\newcommand{\StdLibIV}{$-$3.5}
\newcommand{\FixLibIV}{$-$25.0}

\newcommand{\RiseStdLibFourSixteen}{38}
\newcommand{\RiseFixLibFourSixteen}{13}

\newcommand{\QTernTrainXVI}{80.7}

\newcommand{\QTernAwareMeaXVI}{$-$2.2}

\newcommand{\QTernAwareTrainXVI}{100.0}

\newcommand{\TaskFormationLibXVI}{95.5}

\newcommand{\TaskObstaclesLibVIII}{88.7}

\newcommand{\TaskChaseNoII}{31.7}

\newcommand{\TaskChaseMeaII}{21.7}
\newcommand{\TaskChaseLibII}{78.3}

\newcommand{\HoverLibThirty}{0.14}
\newcommand{\HoverMeaThirty}{0.75}

\newcommand{\SwMeaXVI}{$-$1.2}

\newcommand{\PwLibLow}{$-$5.89}

\newcommand{\PwLibHigh}{$-$0.70}
\newcommand{\PwLibHighCI}{$-$1.13 to $-$0.09}

\newcommand{\SwFitXVI}{$-$2.3}

\newcommand{\SwKhundredXVI}{$-$5.6}
\newcommand{\PwKhundredLow}{$-$0.59}

\newcommand{\SwLowNoVIII}{$-$2.3}
\newcommand{\SwLowNoXII}{$-$13.9}
\newcommand{\SwLowNoXVI}{$-$12.0}

\newcommand{\SwLowMeaXII}{$-$20.6}
\newcommand{\SwLowMeaXVI}{$-$17.4}

\newcommand{\SwTSeventeenNoXII}{$-$5.6}
\newcommand{\SwTSeventeenNoXVI}{$-$4.1}

\newcommand{\SwTTwentyNoXII}{$-$5.4}
\newcommand{\SwTTwentyNoXVI}{$-$3.5}

\newcommand{\SwTTwentysixNoXII}{$-$4.7}
\newcommand{\SwTTwentysixNoXVI}{$-$2.5}

\newcommand{\SwTSeventeenMeaXII}{$-$4.6}
\newcommand{\SwTSeventeenMeaXVI}{$-$1.9}

\newcommand{\SwNoAfXVI}{$-$2.6}

\newcommand{\SwLowNoAfXII}{$-$3.8}
\newcommand{\SwLowNoAfXVI}{$-$3.4}

\newcommand{\SwLowMeaAfXII}{$-$5.7}
\newcommand{\SwLowMeaAfXVI}{$-$4.9}

\newcommand{\SwSpreadXII}{$-$3.9}
\newcommand{\SwSpreadXVI}{$-$3.0}

\newcommand{\GBlocksNoIV}{$-$0.2}

\newcommand{\GBlocksNoVIII}{$-$0.4}

\newcommand{\GBlocksNoXVI}{$-$0.1}

\newcommand{\GBlocksNoXXXII}{$-$0.1}

\newcommand{\GBlocksMeaIV}{0.0}

\newcommand{\GBlocksMeaXXXII}{$-$0.1}

\newcommand{\GBlocksLibIV}{$-$17.2}

\newcommand{\GBlocksLibVIII}{$-$24.1}

\newcommand{\GBlocksLibXVI}{$-$22.3}

\newcommand{\GBlocksLibXXXII}{$-$24.7}

\newcommand{\GBlocksLowNoIV}{$-$2.2}

\newcommand{\GBlocksLowNoVIII}{$-$1.7}

\newcommand{\GBlocksLowNoXVI}{$-$1.0}

\newcommand{\GBlocksLowNoXXXII}{$-$0.4}

\newcommand{\GBlocksLowMeaIV}{$-$6.0}

\newcommand{\GBlocksLowMeaVIII}{$-$10.0}

\newcommand{\GBlocksLowMeaXVI}{$-$6.3}

\newcommand{\GBlocksLowMeaXXXII}{$-$5.8}

\newcommand{\GFastNoII}{$-$82.5}

\newcommand{\GDwrandAbsMeaXII}{99.8}

\newcommand{\GDwrandAbsLibXVI}{55.6}

\newcommand{\GDwtrainNoXII}{$-$1.1}

\newcommand{\GDrAbsLibXVI}{58.9}

\newcommand{\GFixedLowMeaIV}{$-$9.2}

\newcommand{\GFixedLowMeaXII}{$-$3.4}

\newcommand{\GFixedLowMeaXVI}{$-$4.1}

\newcommand{\MsCollMeaXII}{0.16}

\newcommand{\MsTgoalMeaXII}{0.14}

\newcommand{\MsTgoalLibXVI}{2.34}

\newcommand{\CcNoXVIContact}{27}

\newcommand{\CcNoXVITotal}{43}

\newcommand{\CcMeaXVITotal}{20}

\newcommand{\CcLibXVINearlevel}{317}

\newcommand{\CcLibXVITotal}{547}

\newcommand{\CcLowNoXVIContact}{84}

\newcommand{\CcLowNoXVITotal}{190}

\newcommand{\CcLowMeaXVIOverhead}{70}

\newcommand{\CcLowMeaXVITotal}{270}

\newcommand{\RNcPlainNoXII}{$-$7.4}

\newcommand{\RNcPlainLibXVI}{$-$39.1}

\newcommand{\RTouchXII}{3.8}

\newcommand{\RNcMaxMea}{3.6}
\newcommand{\REncCircleII}{0.11}

\newcommand{\REncCircleXVI}{0.66}

\newcommand{\REncFixedXVI}{0.60}
\newcommand{\REncBlocksMin}{0.30}
\newcommand{\REncBlocksMax}{0.32}
\newcommand{\RRankPolicies}{65}
\newcommand{\RRankNoEnc}{0.56}

\newcommand{\RRankNoDrones}{0.35}

\newcommand{\RRankMeaEnc}{0.36}

\newcommand{\RRankMeaDrones}{0.37}

\newcommand{\RRankLibEnc}{0.77}
\newcommand{\RRankLibEncCI}{0.67, 0.84}
\newcommand{\RRankLibDrones}{0.61}
\newcommand{\RRankLibDronesCI}{0.52, 0.68}

\newcommand{\REncSpreadLib}{18}

\newcommand{\RLfLowNoVIII}{$-$0.5}
\newcommand{\RLfLowNoXII}{$-$13.1}
\newcommand{\RLfLowNoXVI}{$-$6.3}

\newcommand{\RXLibII}{0.0}
\newcommand{\RXLibIV}{$-$2.0}

\newcommand{\RXLibVIII}{$-$20.3}
\newcommand{\RXLibXII}{$-$24.0}
\newcommand{\RXLowNoII}{$-$5.0}

\newcommand{\RRpFastNoXVIShare}{92}

\newcommand{\RRpFastNoIIShare}{99}

\newcommand{\RLoneStdSafe}{1}
\newcommand{\RLoneStdFirst}{1.2}

\newcommand{\RLoneLowSafe}{0.7}

\newcommand{\RLoneLowAfAtMax}{1}
\newcommand{\RCutNoContactLo}{37}
\newcommand{\RCutNoContactHi}{65}

\newcommand{\RCutLibNearlevelLo}{42}
\newcommand{\RCutLibNearlevelHi}{74}

\newcommand{\RJLibXVICrashes}{547}
\newcommand{\RJLibXVIAlone}{5}

\newcommand{\RJLibXVISurvivors}{1053}
\newcommand{\RJLibXVISurvivorsCrashed}{1}

\newcommand{\RJLowNoXVICrashes}{190}
\newcommand{\RJLowNoXVIAlone}{132}
\newcommand{\RJLowNoXVIContact}{84}
\newcommand{\RJLowNoXVIContactAlone}{30}

\newcommand{\RJLowNoXVIOther}{106}
\newcommand{\RJLowNoXVIOtherAlone}{102}
\newcommand{\RJLowNoXVISurvivors}{1410}
\newcommand{\RJLowNoXVISurvivorsCrashed}{0}

\newcommand{\RJLowNoXVIAloneShare}{69}

\newcommand{\BlocksLowSentence}{The same holds for the low-thrust drone, whose gap grew with size on the standard circle (Section~\ref{sec:thrust}): in the blocks layout it is \GBlocksLowNoIV, \GBlocksLowNoVIII, \GBlocksLowNoXVI\ and \GBlocksLowNoXXXII\ points at 4, 8, 16 and 32 drones with no downwash, and \GBlocksLowMeaIV, \GBlocksLowMeaVIII, \GBlocksLowMeaXVI\ and \GBlocksLowMeaXXXII\ with the measured version; with fixed start spacing it is \GFixedLowMeaIV, \GFixedLowMeaXII\ and \GFixedLowMeaXVI\ at 4, 12 and 16 drones under the measured version.}
\newcommand{\CrashLowSentence}{With the low-thrust drone and no downwash, \CcLowNoXVIContact\ of \CcLowNoXVITotal\ crashes at 16 drones follow contact and most of the rest have no clear cause; with the measured downwash added, \CcLowMeaXVIOverhead\ of \CcLowMeaXVITotal\ follow a push from overhead, which a drone with little spare thrust cannot always ride out.}

\title{Simulator-to-Simulator Gap of Learned Quadrotor Swarms}
\author{Joyjeet Singh\\Independent Researcher, Chandigarh, India\\\texttt{joyjeetsingh1@gmail.com}}
\date{}

\begin{document}
\maketitle

\begin{abstract}
The largest real flight of a quadrotor swarm policy learned in simulation that we found used 12 drones, and no study we found has measured whether the loss on transfer grows with swarm size. We measure it in a controlled simulator-to-simulator study: policies trained with PPO in a fast point-mass simulator are tested in gym-pybullet-drones at 2 to 32 drones, 5 seeds each, under many versions of the test simulator. Under the downwash formula shipped with the simulator, success falls by \SlopePlainLibLowAbs\ points per extra drone up to 8 drones and then levels off near 40 points lost; almost all of that comes from height gaps under 10\,cm, where the formula pushes far harder than two published Crazyflie measurements. With downwash matched to those measurements, or with a wake that widens with depth, the gap stays within a few points of zero at every size, even when success also requires never touching another drone. Cutting the drone's thrust-to-weight ratio from the model's 2.25 to 1.4, the best case reported for a Crazyflie on stock motors, makes the gap grow from 8 drones on, but mostly through the simulator's controller: it clips each motor on its own, and with the Crazyflie firmware's rule of lowering all four motors together most of that loss goes away. At 1.7 and above the gap is close to the model's own. When the crowding at each crossing is held fixed, the gap stays roughly flat up to 32 drones. Domain randomisation, training with downwash and refitting the training simulator change little. All code and every number in the paper run on an ordinary processor without a GPU and will be released with the paper.

\end{abstract}

\section{Introduction}

Quadrotor swarm policies trained only in simulation have now flown on real drones~\cite{riviere2020glas,batra2021decentralized,ourari2022nearest,huang2024collision,geles2026superhuman,tang2026agilepe,chiu2025learn}. The largest real swarm we found is 12 Crazyflies, flown with a policy learned by imitation in simulation~\cite{riviere2020glas}; reinforcement-learned swarms have flown with at most 8~\cite{batra2021decentralized,huang2024collision}, while the same papers train or evaluate 32 to 128 drones in simulation. Whether the loss on transfer, the gap between the training simulator and the world the policy is deployed in, grows as the swarm grows has, to our knowledge, not been measured: no study we found flies the same policy at several real swarm sizes and compares the loss. Studies of the gap itself measure how well simulated scores predict real ones for single robots~\cite{kadian2020sim2real}, not how the gap scales with the number of robots. The nearest evidence is a real racing study whose completion rate fell from 100\% with 2 and 3 drones to 90.87\% with 4~\cite{geles2026superhuman}, too few sizes to show a trend.

This matters for planning: if the gap grows with size, results at 8 drones say little about 50. A swarm differs from one drone mainly through interactions: drones must avoid one another, and the air pushed down by one drone's propellers, its \emph{downwash}, pushes on any drone below it. Learning that push from real data cut worst-case height errors in close formation by up to four times~\cite{shi2020neuralswarm}, so it is a natural suspect for a size-dependent gap.

We study the question with a second simulator standing in for the real world. Policies are trained in a fast point-mass simulator with no downwash and tested in gym-pybullet-drones~\cite{panerati2021learning}, a rigid-body simulator with rotor physics, ground effect, drag and an optional downwash model, at 2 to 32 drones. This is a simulator-to-simulator study: it can show which modelling choices make the gap grow with size, not how large the real gap is.

Section~\ref{sec:results} gives the results in the order of the abstract, and Section~\ref{sec:discussion} the lessons and limits.

\section{Related work}

\paragraph{Learned swarm control transferred to real drones.} GLAS~\cite{riviere2020glas} learned a local planner by imitating a global one in simulation and ran it on board up to 12 Crazyflies. Ourari et al.~\cite{ourari2022nearest} and Chiu et al.~\cite{chiu2025learn} flew reinforcement-learned collision avoidance on 6 Crazyflies. Batra et al.~\cite{batra2021decentralized} trained shared swarm policies end to end in their own simulator and flew them on up to 8 Crazyflies; Huang et al.~\cite{huang2024collision} added obstacles and attention over neighbours, again with 8 real drones and 32 in simulation, using the QuadSwarm simulator~\cite{huang2023quadswarm}, which builds on the single-drone transfer of Molchanov et al.~\cite{molchanov2019sim}. Geles et al.~\cite{geles2026superhuman} trained four racing drones against each other with a particle-based downwash approximation and raced up to four real drones; AgilePE~\cite{tang2026agilepe} flew a learned pursuer against an evader for 10 crash-free real flights. Choi et al.~\cite{choi2026payload} flew learned payload-carrying teams of up to six Crazyflies, and two teams (eight drones) at once. None of these, as far as we can tell, reports how the transfer gap changes with the real swarm size.

\paragraph{Downwash.} Neural-Swarm~\cite{shi2020neuralswarm} and Neural-Swarm2~\cite{shi2021neuralswarm2} learned the interaction forces between nearby multirotors from flight data and used them in control; the first reports the downwash between two Crazyflies hovering 30\,cm apart as about 9\,g. Kiran et al.~\cite{kiran2025downwash} measured static and moving Crazyflie pairs on force sensors and found a 35\% thrust loss when stacked 13\,cm apart, fading by about 60\,cm. Gielis et al.~\cite{gielis2023aggregate} measured forces on a 700\,g multirotor flying among others and showed that summing pairwise models can misjudge the total by up to about 3\,N. gym-pybullet-drones~\cite{panerati2021learning} ships an analytic model whose constants were identified experimentally. We compare the gap under that model, under weaker versions matched to the measurements, and with no downwash.

\paragraph{Closing the gap.} Domain randomisation~\cite{tobin2017domain,peng2018sim} trains over a range of physics so the deployed world looks like one more sample. We test it alongside the alternative of modelling the missing effect directly in the training simulator.

\paragraph{Small policies.} Microcontrollers on small drones have little memory. Ternary weight networks~\cite{li2016ternary} keep three levels per weight; training through the rounding uses a straight-through gradient~\cite{bengio2013estimating}. We report how rounding after training and training with ternary weights interact with swarm size.

\section{Setup}
\label{sec:setup}

\paragraph{Task.} $N$ drones start on a circle of radius $0.75$\,m at a mean height of $1$\,m (each start and goal gets a random height offset of up to $\pm0.15$\,m, a random radius offset of up to $\pm0.05$\,m and a small angle offset) and must fly to the point straight across, so every path crosses near the centre. An episode lasts 8\,s. A drone \emph{succeeds} if it ends within $0.2$\,m of its goal and has not crashed; the success rate is the share of drones that succeed. Two drones \emph{collide} when their centres come within $0.15$\,m. In the test simulator a drone \emph{crashes} when it falls below $0.1$\,m or tilts past $1.2$\,rad. We study $N\in\{2,4,6,8,12,16\}$. With the circle fixed, adding drones also packs them closer; Section~\ref{sec:spacing} separates the two.

\paragraph{Training simulator.} A vectorised point-mass simulator in NumPy. Each drone follows its commanded velocity (at most $1$\,m/s per axis) with a delayed second-order response in the horizontal plane and a first-order lag in height. The constants (natural frequency $7.0$\,rad/s, damping $0.5$, gain $0.975$, a two-step delay, and a $0.08$\,s height lag) were fitted by system identification to a single drone flown in the test simulator; the fitted model tracks it with a velocity error of $0.14$\,m/s horizontally and $0.07$\,m/s vertically (root mean square). There are no rotors, no tilt, no contact and, unless stated, no downwash: drones may pass through one another and are only penalised for coming close. With domain randomisation~\cite{tobin2017domain,peng2018sim}, every episode draws new response constants (each varied by 15 to 60\%), a different delay and $1$\,cm of sensor noise.

\paragraph{Test simulator.} gym-pybullet-drones~\cite{panerati2021learning} (MIT licence, commit \texttt{a997b05}) with its Crazyflie~2.x model (27\,g, thrust-to-weight $2.25$), ground effect and drag, physics at 240\,Hz and the library's PID position controller at 48\,Hz. The policy acts at 24\,Hz in both simulators and sends the same velocity commands, which the controller tracks. Both simulators are scored on identical layouts drawn from a fixed seed.

\paragraph{Downwash: what is known.} The library models the push of a drone above on a drone below as
\begin{align}
F(\Delta z,\Delta r) ={}& s\,C_1\Big(\frac{r_p}{4\,\max(\Delta z,\,z_0)}\Big)^{2} \nonumber\\
&\times\exp\!\Big(-\tfrac12\big(\tfrac{\Delta r}{C_2 \max(\Delta z,z_0) + C_3}\big)^{2}\Big),
\label{eq:dw}
\end{align}
with $C_1=2267.18$, $C_2=0.16$, $C_3=-0.11$, propeller radius $r_p=2.31$\,cm, applied when the other drone is higher ($\Delta z>0$) and within 10\,m horizontally; as shipped, $s=1$ and $z_0=0$. Its authors identified the constants experimentally and compared one simulated flight with a real one, two Crazyflies crossing at heights of 0.5 and 1\,m, reporting a close match in position~\cite{panerati2021learning}. Two direct measurements disagree with it near the drone. Shi et al.\ report that ``the downwash for two Crazyflie quadrotors hovering 30\,cm on top of each other is only $-9$\,g''~\cite{shi2020neuralswarm}; Eq.~\eqref{eq:dw} gives 0.84\,N there, about 86\,g-force, more than the 48\,g of thrust their Crazyflie could make on stock motors~\cite{shi2020neuralswarm}, so it could not have hovered in that spot. Kiran et al.\ measured a Crazyflie stacked 13\,cm under another losing 35\% of its hover thrust, with the loss fading by about 60\,cm~\cite{kiran2025downwash}; Eq.~\eqref{eq:dw} gives about 17 drone weights at 13\,cm. The formula's single real flight crossed briefly at 0.5\,m, where its Gaussian width is only about 3\,cm, so the two sources can both be right only if the real push is weak near the drone, which is what the measurements say. In the test simulator itself, a drone told to hover 30\,cm under another is driven from 1.0\,m to \HoverLibThirty\,m within 3\,s under the shipped formula (Appendix~\ref{app:crashes}). We therefore treat the shipped formula as an upper bound and test several weaker versions.

\begin{figure}[t]\centering
\includegraphics[width=\linewidth]{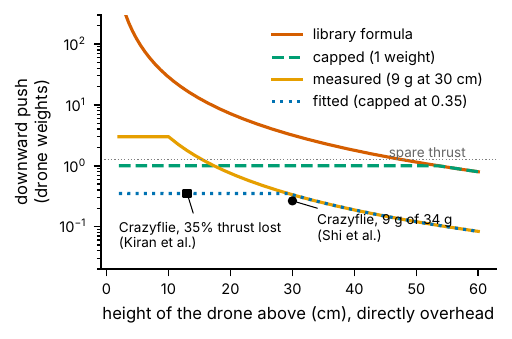}
\caption{Downward push on a drone directly below another, in weights of our 27\,g drone, for the downwash versions with a nonzero push. Dot: Shi et al.~\cite{shi2020neuralswarm}, 9\,g on a 34\,g Crazyflie at 30\,cm (our measured version applies the same 9\,g-force to the lighter drone, so it sits slightly above the dot). Square: Kiran et al.~\cite{kiran2025downwash}, a 35\% thrust loss stacked 13\,cm apart. Dotted grey: the thrust our model drone has to spare above hovering.}
\label{fig:profile}
\end{figure}

\paragraph{Downwash versions tested.} (Fig.~\ref{fig:profile})
\begin{itemize}\setlength\itemsep{0pt}
\item \textbf{none}: $F=0$.
\item \textbf{library}: as shipped. Directly overhead at 30\,cm it pushes with about 3.2 times our drone's weight, and it grows without bound as $\Delta z\to0$.
\item \textbf{capped}: the library formula limited to one drone weight per drone above.
\item \textbf{measured}: $s=0.105$, so the push at 30\,cm directly overhead is the 9\,g-force of~\cite{shi2020neuralswarm} (0.088\,N), and $z_0=10$\,cm so the push stays finite. It is still stronger than~\cite{kiran2025downwash} close in: about 1.8 drone weights at 13\,cm against their 0.35.
\item \textbf{fitted}: the measured version capped at 0.35 drone weights, which agrees with both measurements.
\item \textbf{spreading wake}: a wake that widens as it travels down, unlike Eq.~\eqref{eq:dw}. Directly overhead it pushes with 0.35 drone weights up to 13\,cm, 0.088\,N at 30\,cm and nothing from 62\,cm, where Kiran et al.\ find the loss gone~\cite{kiran2025downwash}, with straight lines in between; off the axis it falls as a Gaussian with a width of 4\,cm plus a tenth of the height gap. The spreading rate is assumed, not measured.
\item \textbf{strength sweep}: $s\in\{0.2, 0.35, 0.6, 1.0\}$ with $z_0=10$\,cm. The last has the library's strength without its blow-up near level flight, which separates the formula's strength from its shape.
\item \textbf{thrust}: none and measured with the drone's thrust-to-weight changed from the model's 2.25 to 1.4, 1.7, 2.0 or 2.6 (and the library formula at 1.4). Shi et al.\ give 1.4 as the best case for their 34\,g Crazyflie on stock motors~\cite{shi2020neuralswarm}.
\item \textbf{attitude first}: the same with the motor rule of the current Crazyflie firmware (Section~\ref{sec:thrust}).
\end{itemize}
The Gaussian width $|C_2\Delta z+C_3|$ is 0.11\,m for a drone at the same height and shrinks as the drone above gets higher, to zero at $\Delta z\approx0.69$\,m, before growing again. A real propeller wash spreads as it travels down, so the formula's wash is narrowest exactly where a real one should be wide, and widest for near-level neighbours, on which the uncapped formula pushes hard.

\paragraph{Policy.} One network is shared by every drone, as in~\cite{batra2021decentralized,huang2024collision}. A drone observes its goal offset (capped at 2\,m), its velocity, its previous command, and the relative position and velocity of its two nearest neighbours, the number that worked best in~\cite{huang2024collision}. Neighbours are encoded with a deep-sets layer~\cite{zaheer2017deepsets} (a shared two-layer encoder averaged over neighbours, with empty slots masked), so the same network runs at every swarm size. The actor embeds its own state and each neighbour into 64 units, then passes both through two more 64-unit layers (tanh throughout) to a mean velocity command; it holds 17{,}859 parameters, or 71\,kB in float32.

\paragraph{Training.} PPO~\cite{schulman2017ppo}, with one actor and one critic shared by all drones, 256 learning drones per update (so $256/N$ parallel swarms), 300 updates of one 8-second episode each ($14.7$ million drone-steps), learning rate $3\times10^{-4}$, $\gamma=0.99$, $\lambda=0.95$, clip $0.2$, four epochs, minibatches of 4096. The reward pays progress toward the goal and penalises contact, closeness under $0.3$\,m, command size and command changes. All arithmetic is float32 on CPU (one thread per run on a 4-core 2.1\,GHz Xeon); a run takes about 10 minutes. Every training variant uses 5 seeds per size, except the formation, obstacle and chase tasks and the smaller policies, which use 3.

\paragraph{Measures.} For each trained policy we fly 20 layouts at its own size in the training simulator and in each test condition, and define the \emph{gap} as test minus training score on the same layout. Intervals are 95\% bootstrap intervals that resample seeds and then layouts within each seed. To summarise growth we fit a straight line of gap against $N$ for each seed and report the mean slope. Because the training simulator lets drones pass through each other, a drone there can touch another and still count as a success; at 12 drones \RTouchXII\% of drones do. We therefore also report a stricter score, in both simulators, that counts a drone as failed if it ever comes within the collision distance of another. To measure crowding we count, in the training simulator, how many times per flight each drone comes within 0.3\,m of another (a \emph{close encounter}), the distance inside which the training reward starts to penalise closeness.

\section{Results}
\label{sec:results}

\begin{table*}[t]\centering\small
\caption{Success gap (test minus training simulator, percentage points) at the training size, plain training. Brackets: 95\% bootstrap interval over seeds, then layouts. Last row: mean slope of a per-seed straight-line fit, points per extra drone, 2 to 16 drones.}
\label{tab:size}
\begin{tabular}{rrllll}\toprule
drones & seeds & no downwash & capped & measured & library \\\midrule
2 & 5 & 0.0 [0.0, 0.0] & 0.0 [0.0, 0.0] & 0.0 [0.0, 0.0] & $-$1.0 [$-$3.5, 0.0] \\
4 & 5 & 0.0 [0.0, 0.0] & 0.0 [0.0, 0.0] & 0.0 [0.0, 0.0] & $-$3.5 [$-$6.8, $-$1.0] \\
6 & 5 & 0.0 [0.0, 0.0] & $-$0.7 [$-$2.0, 0.0] & 0.0 [0.0, 0.0] & $-$17.5 [$-$26.7, $-$9.3] \\
8 & 5 & $-$0.1 [$-$0.8, 0.0] & $-$0.9 [$-$2.2, 0.0] & $-$0.1 [$-$0.8, 0.0] & $-$35.6 [$-$41.5, $-$30.2] \\
12 & 5 & $-$4.2 [$-$7.8, $-$1.2] & $-$4.7 [$-$9.3, $-$0.7] & $-$2.3 [$-$4.8, $-$0.2] & $-$41.8 [$-$50.7, $-$31.8] \\
16 & 5 & $-$2.8 [$-$6.5, $-$0.4] & $-$9.9 [$-$13.9, $-$6.2] & $-$1.2 [$-$3.9, 0.0] & $-$41.2 [$-$46.9, $-$36.4] \\
\midrule
slope & & $-$0.29 & $-$0.71 & $-$0.14 & $-$3.25 \\
\bottomrule\end{tabular}
\end{table*}

\begin{figure*}[t]\centering
\includegraphics[width=\linewidth]{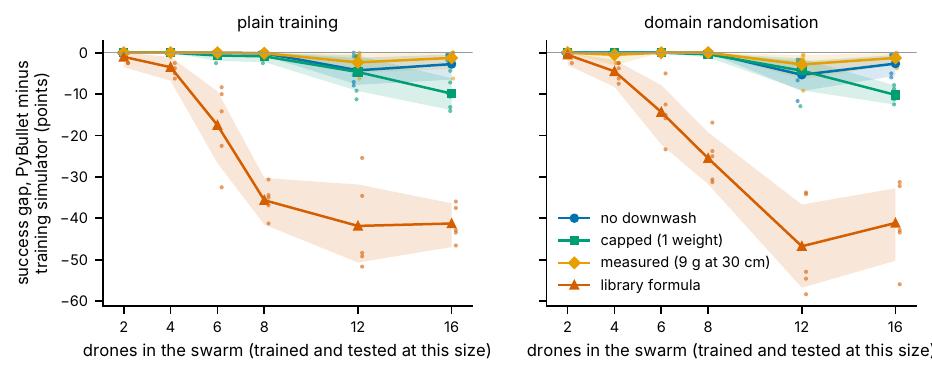}
\caption{Success gap against swarm size for each downwash version (line: mean over seeds; band: 95\% bootstrap interval; dots: single seeds). Left, plain training, 5 seeds per size; right, domain randomisation, 5 seeds.}
\label{fig:size}
\end{figure*}

\subsection{The gap grows with size only under the shipped downwash}
\label{sec:size}
\begin{figure*}[t]\centering
\includegraphics[width=\linewidth]{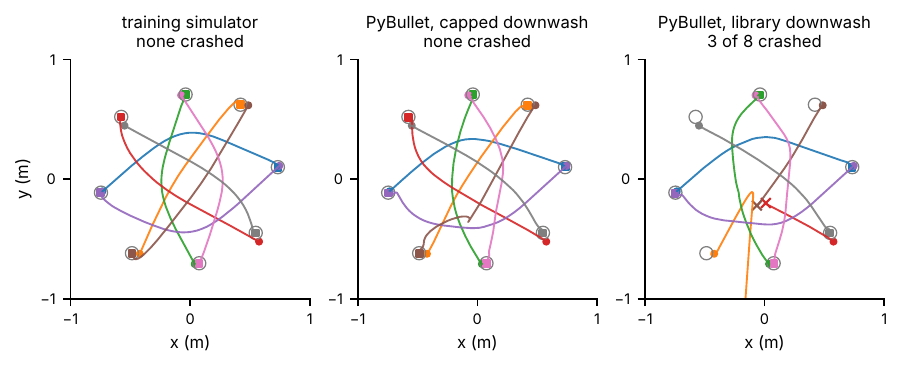}
\caption{One 8-drone swap (seed 0, a layout whose crash count is typical for this policy), seen from above. Dots: starts; squares: ends; crosses: crashes; open circles: goals. The same policy and layout in the training simulator, the test simulator with capped downwash, and with the library formula.}
\label{fig:snap}
\end{figure*}

Table~\ref{tab:size} and Fig.~\ref{fig:size} give the main comparison. With the measured downwash, the success gap stays within \MaxAbsPlainMea\ points of zero at every size from 2 to 16 drones (the widest interval reaches $-$\WorstLowPlainMea), and its straight-line slope is \SlopePlainMeaHigh\ points per extra drone, no larger than with no downwash at all (\SlopePlainNoHigh). Under the shipped formula the gap grows by \SlopePlainLibLowAbs\ points per extra drone between 2 and 8 drones (the five seeds range from \SlopePlainLibLowRange), from \GapPlainLibII\ at 2 drones to \GapPlainLibVIII\ at 8, and then levels off: its slope from 8 to 16 drones is \PwLibHigh\ points per drone [\PwLibHighCI]. Most of that loss is drones that crashed (Fig.~\ref{fig:snap} shows one 8-drone flight): \CrashPlainLibVIII\% of drones at 8 and \CrashPlainLibXVI\% at 16. Capping the push at one drone weight leaves a small gap up to 8 drones (\GapPlainCapVIII) and a larger one at 16 (\GapPlainCapXVI), where most of the loss is drones still flying but short of their goal rather than crashes (\CrashPlainCapXVI\% crashed). The small losses with no downwash and with the measured version at 12 and 16 drones (\GapPlainNoXII\ and \GapPlainMeaXII\ at 12) are crashes, mostly after contact (Section~\ref{sec:crashes}). Domain randomisation leaves this picture unchanged (Fig.~\ref{fig:size}, right). The stricter score, which also fails a drone that touches another, makes most gaps slightly larger but changes none of this (Table~\ref{tab:nc}): with the measured downwash the gap stays within \RNcMaxMea\ points of zero, with no downwash it reaches \RNcPlainNoXII\ at 12 drones, and under the shipped formula it is \RNcPlainLibXVI\ at 16.

\begin{table}[t]\centering\small
\caption{Success gap (points) when success also requires never coming within the collision distance (0.15\,m) of another drone, in both simulators; plain training, 5 seeds. Last row: share of drones (\%) that touched another in the training simulator, which lets them pass through each other.}
\label{tab:nc}
\resizebox{\linewidth}{!}{\begin{tabular}{lrrrrrr}\toprule
test & 2 & 4 & 6 & 8 & 12 & 16 \\\midrule
none & 0.0 & 0.0 & $-$2.0 & $-$1.2 & $-$7.4 & $-$5.7 \\
capped (1 weight) & 0.0 & 0.0 & $-$1.0 & $-$1.9 & $-$6.8 & $-$8.6 \\
measured & 0.0 & 0.0 & 0.0 & $-$0.1 & $-$3.6 & $-$2.3 \\
fitted & 0.0 & 0.0 & $-$1.7 & $-$0.4 & $-$5.8 & $-$3.4 \\
library, as shipped & $-$0.5 & $-$3.5 & $-$17.2 & $-$34.0 & $-$36.1 & $-$39.1 \\
low thrust, none & 0.0 & 0.0 & $-$3.3 & $-$4.0 & $-$17.0 & $-$15.4 \\
low thrust, measured & $-$0.5 & 0.0 & $-$4.0 & $-$6.4 & $-$19.8 & $-$17.9 \\
\midrule
touched in training (\%) & 0.0 & 0.0 & 0.3 & 1.2 & 3.8 & 3.0 \\
\bottomrule\end{tabular}}
\end{table}

So whether one concludes that ``the gap grows with swarm size'' depends first on the downwash model. With the one shipped in the simulator, a study stopping at 8 drones would report a steep, steady rise; with a version matched to measurement there is no rise to report, at least with the simulator's generous thrust.

\subsection{Which part of the shipped formula grows the gap}
\label{sec:sweep}
\begin{figure*}[t]\centering
\includegraphics[width=\linewidth]{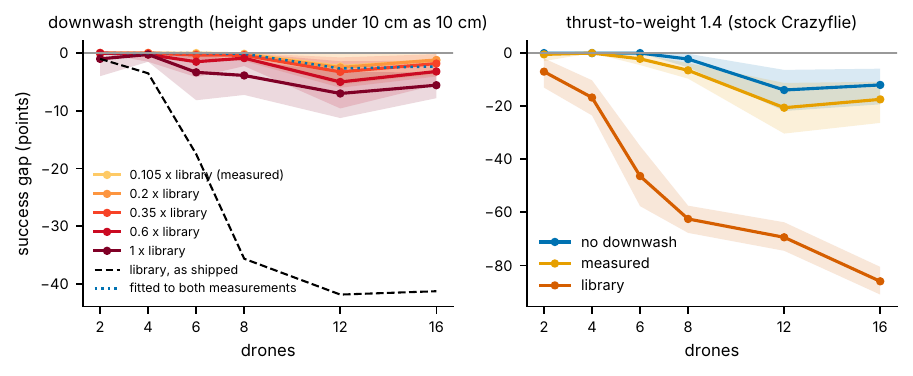}
\caption{Left: success gap against swarm size as the downwash strength rises from the measured value ($s=0.105$) to the library's ($s=1$), all with height gaps under 10\,cm counted as 10\,cm; dashed, the formula as shipped; dotted, the version fitted to both measurements. Right: the same policies with the drone's thrust-to-weight cut from 2.25 to 1.4, Shi et al.'s best case on stock motors. Plain training, 5 seeds; bands are 95\% intervals.}
\label{fig:sweep}
\end{figure*}

The shipped formula differs from the measured version in two ways: it is about ten times stronger everywhere, and it grows without bound as the height gap closes. The strength sweep separates them (Table~\ref{tab:all}, Fig.~\ref{fig:sweep}, left). Keeping the measured version's floor of 10\,cm on the height gap and raising the strength step by step to the library's own ($s=1$) costs little: the gap at 16 drones goes from \SwMeaXVI\ points at the measured strength to \SwKhundredXVI\ at the library's, and its slope from 2 to 8 drones is \PwKhundredLow\ points per extra drone, against \PwLibLow\ for the formula as shipped. Almost all of the shipped formula's effect therefore comes from its behaviour at height gaps under 10\,cm, where it pushes with tens to hundreds of drone weights. The version fitted to both measurements, capped at 0.35 weights, gives a gap of \SwFitXVI\ points at 16 drones, and the spreading wake, which drops the library's narrowing shape altogether, gives \SwSpreadXII\ and \SwSpreadXVI\ at 12 and 16, the same as no downwash (\GapPlainNoXII\ and \GapPlainNoXVI).

\subsection{Spare thrust and the motor rule}
\label{sec:thrust}
The simulator's Crazyflie model can make 2.25 times its weight in thrust. Shi et al.\ give 1.4 as the best case for their 34\,g Crazyflie on its stock motors with a full battery, and changed motors to reach 2.6 for their close flights~\cite{shi2020neuralswarm}; the maker lists a takeoff weight of 29\,g~\cite{bitcraze2021datasheet}. We therefore tested thrust-to-weight ratios of 1.4, 1.7, 2.0 and 2.6 (Table~\ref{tab:all}). Only 1.4 makes the gap grow with size: with no downwash it is \SwLowNoVIII, \SwLowNoXII\ and \SwLowNoXVI\ points at 8, 12 and 16 drones, almost all of it crashes, while at 1.7 it is \SwTSeventeenNoXII\ and \SwTSeventeenNoXVI\ at 12 and 16, at 2.0 \SwTTwentyNoXII\ and \SwTTwentyNoXVI, and at 2.6 \SwTTwentysixNoXII\ and \SwTTwentysixNoXVI, close to the model's own \GapPlainNoXII\ and \GapPlainNoXVI. With the measured downwash added, 1.4 gives \SwLowMeaXII\ and \SwLowMeaXVI\ at 12 and 16, and 1.7 gives \SwTSeventeenMeaXII\ and \SwTSeventeenMeaXVI.

Three checks show what the 1.4 crashes are. First, refitting the training simulator to the 1.4 drone (its fitted climb limit, 4\,m/s$^2$, matches the drone's spare thrust) and training 30 new policies leaves the growth (\RLfLowNoVIII, \RLfLowNoXII\ and \RLfLowNoXVI\ points at 8, 12 and 16 drones), so it is not a mismatch in how fast the drone responds. Second, replaying each crashed drone's own commands on a lone drone, with no other drone and so no contact or downwash, repeats most of the crashes (Section~\ref{sec:crashes}): in a crowd the policy commands sharp dodges that the drone cannot fly even alone. A lone drone given random command jumps every 0.5\,s shows the limit: the model drone survives jumps of up to \RLoneStdSafe\,m/s on each axis and the 1.4 drone up to \RLoneLowSafe\,m/s, below the 1\,m/s the policies may command.

Third, the limit comes from the controller's motor rule. When the library's controller asks a motor for more than it can give, it clips that motor alone, which also cuts the turning moment that keeps the drone level. The Crazyflie firmware now lowers all four motors by the same amount instead, giving up height before balance~\cite{bitcraze2023capping}. With that rule and thrust 1.4, the gap at 12 and 16 drones is \SwLowNoAfXII\ and \SwLowNoAfXVI\ points with no downwash and \SwLowMeaAfXII\ and \SwLowMeaAfXVI\ with the measured downwash, and a lone drone given random jumps of 1\,m/s crashes in \RLoneLowAfAtMax\ of 3 sequences instead of 3 of 3. With the model's own thrust the rule changes little (\SwNoAfXVI\ at 16 drones). So most of the growth at 1.4 belongs to the simulator's motor rule rather than to spare thrust alone: a size study should give its simulated drone the motor rule of the real one.

\begin{table*}[t]\centering\footnotesize\setlength{\tabcolsep}{3pt}
\caption{Success gap (points) at the training size for the other downwash and thrust versions (the four main versions are in Table~\ref{tab:size}), plain training, 5 seeds. Last two columns: mean per-seed slope (points per extra drone) from 2 to 8 and from 8 to 16 drones, with 95\% bootstrap intervals over seeds. Thrust: the drone's thrust-to-weight ratio (the model's own is 2.25). Attitude first: the motor rule that lowers all four motors together when one would exceed its maximum.}
\label{tab:all}
\begin{tabular}{lrrrrrrll}\toprule
test condition & 2 & 4 & 6 & 8 & 12 & 16 & slope 2--8 & slope 8--16 \\\midrule
fitted (measured, cap 0.35) & 0.0 & 0.0 & 0.0 & $-$0.1 & $-$2.7 & $-$2.3 & $-$0.02 [$-$0.06, 0.00] & $-$0.27 [$-$0.66, $-$0.05] \\
spreading wake & 0.0 & 0.0 & 0.0 & $-$0.1 & $-$3.9 & $-$3.0 & $-$0.02 [$-$0.06, 0.00] & $-$0.36 [$-$0.80, $-$0.09] \\
$s=0.2$ & 0.0 & 0.0 & $-$0.2 & $-$0.2 & $-$2.5 & $-$1.2 & $-$0.05 [$-$0.08, $-$0.01] & $-$0.12 [$-$0.41, 0.06] \\
$s=0.35$ & 0.0 & 0.0 & $-$0.3 & $-$0.4 & $-$3.3 & $-$1.8 & $-$0.07 [$-$0.14, $-$0.01] & $-$0.18 [$-$0.48, 0.02] \\
$s=0.6$ & 0.0 & $-$0.2 & $-$1.5 & $-$0.9 & $-$5.0 & $-$3.2 & $-$0.19 [$-$0.29, $-$0.09] & $-$0.29 [$-$0.63, $-$0.05] \\
$s=1$ (library strength, $z_0=10$\,cm) & $-$1.0 & $-$0.2 & $-$3.3 & $-$3.9 & $-$7.0 & $-$5.6 & $-$0.59 [$-$0.89, $-$0.26] & $-$0.21 [$-$0.52, 0.08] \\
\midrule
thrust 1.4, none & 0.0 & 0.0 & 0.0 & $-$2.3 & $-$13.9 & $-$12.0 & $-$0.34 [$-$0.71, $-$0.09] & $-$1.22 [$-$2.26, $-$0.25] \\
thrust 1.7, none & 0.0 & 0.0 & 0.0 & $-$0.1 & $-$5.6 & $-$4.1 & $-$0.02 [$-$0.06, 0.00] & $-$0.50 [$-$0.99, $-$0.13] \\
thrust 2.0, none & 0.0 & 0.0 & 0.0 & $-$0.1 & $-$5.4 & $-$3.5 & $-$0.02 [$-$0.06, 0.00] & $-$0.42 [$-$0.88, $-$0.10] \\
thrust 2.6, none & 0.0 & 0.0 & 0.0 & $-$0.1 & $-$4.7 & $-$2.5 & $-$0.02 [$-$0.06, 0.00] & $-$0.30 [$-$0.73, $-$0.06] \\
thrust 1.4, measured & $-$0.5 & 0.0 & $-$2.2 & $-$6.5 & $-$20.6 & $-$17.4 & $-$1.01 [$-$1.20, $-$0.82] & $-$1.37 [$-$2.63, $-$0.41] \\
thrust 1.7, measured & 0.0 & 0.0 & 0.0 & $-$0.5 & $-$4.6 & $-$1.9 & $-$0.08 [$-$0.13, $-$0.02] & $-$0.17 [$-$0.51, 0.04] \\
thrust 2.0, measured & 0.0 & 0.0 & 0.0 & $-$0.2 & $-$2.9 & $-$1.4 & $-$0.04 [$-$0.08, 0.00] & $-$0.15 [$-$0.49, 0.05] \\
thrust 2.6, measured & 0.0 & 0.0 & 0.0 & $-$0.1 & $-$2.7 & $-$1.4 & $-$0.02 [$-$0.06, 0.00] & $-$0.16 [$-$0.52, 0.05] \\
thrust 1.4, library & $-$7.0 & $-$16.8 & $-$46.3 & $-$62.5 & $-$69.4 & $-$86.0 & $-$9.80 [$-$10.56, $-$9.04] & $-$2.94 [$-$3.40, $-$2.49] \\
\midrule
attitude first, none & 0.0 & 0.0 & 0.0 & $-$0.1 & $-$4.6 & $-$2.6 & $-$0.02 [$-$0.06, 0.00] & $-$0.31 [$-$0.73, $-$0.08] \\
attitude first, thrust 1.4, none & 0.0 & 0.0 & 0.0 & $-$1.4 & $-$3.8 & $-$3.4 & $-$0.21 [$-$0.43, $-$0.04] & $-$0.25 [$-$0.73, 0.12] \\
attitude first, thrust 1.4, measured & 0.0 & 0.0 & $-$0.2 & $-$3.0 & $-$5.7 & $-$4.9 & $-$0.46 [$-$1.04, $-$0.08] & $-$0.23 [$-$0.83, 0.47] \\
\bottomrule\end{tabular}
\end{table*}

\subsection{Size or crowding?}
\label{sec:spacing}
\begin{figure*}[t]\centering
\includegraphics[width=\linewidth]{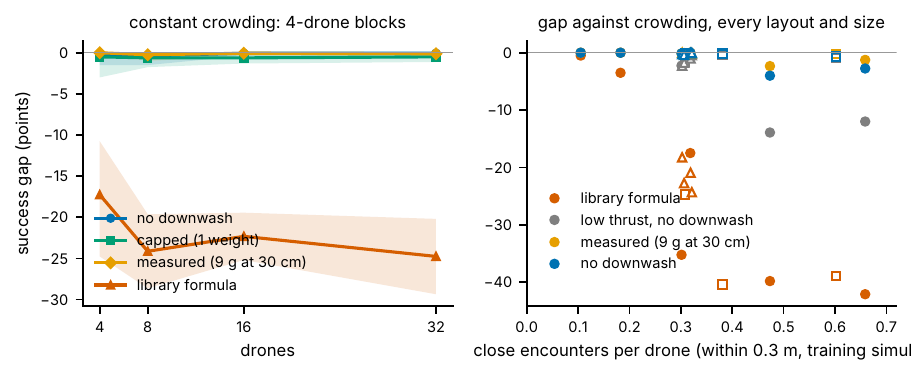}
\caption{Left: success gap in the blocks layout, where crowding at each crossing stays the same as the swarm grows, 4 to 32 drones; plain training, 5 seeds; bands are 95\% intervals. Right: mean success gap against close encounters per drone (within 0.3\,m, counted in the training simulator) for every layout and size; filled circles, standard circle; open squares, fixed start spacing; open triangles, blocks.}
\label{fig:blocks}
\end{figure*}

\begin{figure*}[t]\centering
\includegraphics[width=\linewidth]{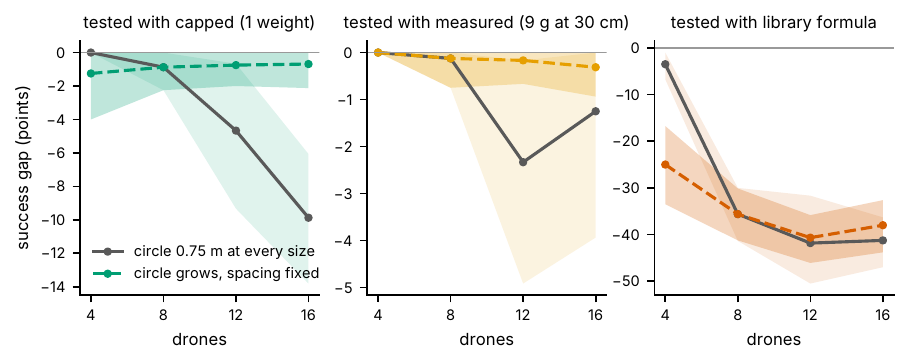}
\caption{Success gap with the circle fixed at 0.75\,m (grey) and with the circle grown so neighbours start as far apart as at 8 drones (colour), 5 seeds. The two agree at 8 drones by construction. Note the different vertical scales.}
\label{fig:fixed}
\end{figure*}

On a fixed circle, more drones also means less room: close encounters per drone in the training simulator rise from \REncCircleII\ at 2 drones to \REncCircleXVI\ at 16. We separate size from crowding in three ways (Figs.~\ref{fig:fixed} and~\ref{fig:blocks}, Table~\ref{tab:cross}).

\paragraph{Fixed start spacing.} We retrained at 4, 12 and 16 drones with the circle grown in proportion to the swarm (radius $0.75\,N/8$\,m), so that neighbours start as far apart as 8 drones do on the standard circle. The capped version's loss at 16 drones disappears (\StdCapXVI\ on the standard circle, \FixCapXVI\ with fixed spacing), and so does its loss at 12 (\StdCapXII\ to \FixCapXII). Under the shipped formula the gap is already \FixLibIV\ at 4 drones packed as closely as 8, against \StdLibIV\ on the roomy standard circle, and it rises by \RiseFixLibFourSixteen\ points from 4 to 16 drones, against \RiseStdLibFourSixteen\ on the standard circle. Fixed start spacing does not fix crowding completely, though: every path still crosses the centre, so more drones still meet there at once (\REncFixedXVI\ encounters per drone at 16, almost as many as on the standard circle).

\paragraph{Constant crowding.} The blocks layout removes that too. Drones fly in blocks of four, each block a diagonal swap on a 0.6\,m square, with blocks 1.2\,m apart; adding drones adds blocks, so every crossing has the same four drones, and encounters per drone stay between \REncBlocksMin\ and \REncBlocksMax\ at every size. Up to 32 drones, the gap stays roughly flat under every version: with no downwash it is \GBlocksNoIV, \GBlocksNoVIII, \GBlocksNoXVI\ and \GBlocksNoXXXII\ points at 4, 8, 16 and 32 drones, under the measured version \GBlocksMeaIV\ to \GBlocksMeaXXXII, and under the shipped formula \GBlocksLibIV, \GBlocksLibVIII, \GBlocksLibXVI\ and \GBlocksLibXXXII, a rise between 4 and 8 drones and none after. \BlocksLowSentence

\paragraph{One policy at several sizes.} Each size so far had its own policies, so a policy that is simply worse at 16 drones would also look like growth. Flying the 16-drone policies at every smaller size rules this out (Table~\ref{tab:cross}): under the shipped formula the same policies have a gap of \RXLibII, \RXLibIV, \RXLibVIII\ and \RXLibXII\ points at 2, 4, 8 and 12 drones, and \GapPlainLibXVI\ at 16. Under the measured version they stay within 2 points at every size. With low thrust the 16-drone policies have a gap of \RXLowNoII\ points even at 2 drones, where policies trained at that size have none, which fits the manoeuvre explanation of Section~\ref{sec:thrust}: they learned to dodge hard.

\paragraph{Encounters, not drone count.} Fig.~\ref{fig:blocks} (right) plots every layout and size against close encounters per drone. Across all \RRankPolicies\ policies, encounters rank the shipped formula's losses better than drone count does (rank correlation \RRankLibEnc\ [\RRankLibEncCI] against \RRankLibDrones\ [\RRankLibDronesCI]), but layouts with the same encounter count still differ by up to \REncSpreadLib\ points, so encounters within 0.3\,m are only a rough measure of the crowding that matters. With no downwash the same holds more weakly (\RRankNoEnc\ against \RRankNoDrones); with the measured version the gap is near zero almost everywhere and neither measure ranks it better (\RRankMeaEnc\ against \RRankMeaDrones).

So in our settings the number of drones matters almost only through how many of them meet at one place; with four drones at every crossing, a swarm of 32 transfers as well as a swarm of 8.

\begin{table}[t]\centering\small
\caption{Success gap (points) for the 16-drone policies flown at every size (16-drone policy) and for the policy trained at that size (own policy); 5 seeds.}
\label{tab:cross}
\resizebox{\linewidth}{!}{\begin{tabular}{llrrrrrr}\toprule
test & policy & 2 & 4 & 6 & 8 & 12 & 16 \\\midrule
none & 16-drone & 0.0 & $-$0.5 & $-$1.7 & $-$1.0 & $-$1.7 & $-$2.8 \\
 & own & 0.0 & 0.0 & 0.0 & $-$0.1 & $-$4.2 & $-$2.8 \\
measured & 16-drone & 0.0 & $-$1.0 & $-$1.7 & $-$1.1 & $-$1.3 & $-$1.2 \\
 & own & 0.0 & 0.0 & 0.0 & $-$0.1 & $-$2.3 & $-$1.2 \\
library, as shipped & 16-drone & 0.0 & $-$2.0 & $-$9.3 & $-$20.3 & $-$24.0 & $-$41.2 \\
 & own & $-$1.0 & $-$3.5 & $-$17.5 & $-$35.6 & $-$41.8 & $-$41.2 \\
low thrust, none & 16-drone & $-$5.0 & $-$10.2 & $-$11.0 & $-$7.4 & $-$7.2 & $-$12.0 \\
 & own & 0.0 & 0.0 & 0.0 & $-$2.3 & $-$13.9 & $-$12.0 \\
\bottomrule\end{tabular}}
\end{table}

\subsection{Can training close the gap?}
\label{sec:dwtrain}
We tried three ways of training beyond the plain one, 5 seeds each (Table~\ref{tab:train}): domain randomisation~\cite{tobin2017domain,peng2018sim}; the measured downwash added to the training simulator, with its strength there fitted so that a drone hovering 20 to 30\,cm under another sinks as far as in the test simulator (within 3\,mm root mean square; the fitted factor of 0.5 stands for the controller, which in the test simulator partly fights the push); and a random downwash strength per episode, drawn between the measured version and the library's.

None of them helps under the shipped formula: at 16 drones test success is \DwPlainLibXVI\% for plain training, \GDrAbsLibXVI\% with domain randomisation, \DwTrainLibXVI\% with the measured downwash and \GDwrandAbsLibXVI\% with a random strength. Under the measured version there is little to fix, but training with downwash does remove what there is: at 12 drones test success rises from \DwPlainMeaXII\% to \DwTrainMeaXII\% (measured downwash in training) and \GDwrandAbsMeaXII\% (random strength), and the gap with no downwash at all shrinks from \GapPlainNoXII\ to \GDwtrainNoXII\ points, perhaps because drones that learned to keep out from under each other also bump into each other less. Matching the training simulator to a measured downwash therefore costs nothing, helps slightly, and does not buy robustness to a much stronger one; randomising the strength does not buy it either.

\subsection{Other measures and a harder swap}
\label{sec:measures}
Under the ordinary score the training simulator scores 100\% success at every size, so the success gap counts only failures in the test simulator. Two finer measures tell the same story (Table~\ref{tab:measures}): with the measured downwash the extra collisions per drone per minute stay at or below \MsCollMeaXII, and drones reach their goals at most \MsTgoalMeaXII\,s later than in training; under the shipped formula they arrive about \MsTgoalLibXVI\,s later at 16 drones, mostly because crashed drones never arrive.

We also trained a faster swap, with commands up to 2\,m/s and 4\,s episodes, to move away from the ceiling. It fails at every size, with \GFastNoII\ points even for 2 drones and no downwash, and for a reason unrelated to swarms: replayed on a lone drone, \RRpFastNoIIShare\% of the 2-drone crashes and \RRpFastNoXVIShare\% of the 16-drone crashes happen again. The stock controller cannot follow command jumps above about \RLoneStdFirst\,m/s (Section~\ref{sec:thrust}), and a point-mass training simulator cannot represent that limit, so we did not refit it and do not report the fast swap further. A harder task needs a training simulator that models the controller's limits, or a smoother command rule.

\begin{table}[t]\centering\small
\caption{Test-simulator success (\%) for four ways of training, 5 seeds each: plain, domain randomisation (DR), the measured downwash in training, and a random downwash strength in training (from the measured to the library's).}
\label{tab:train}
\resizebox{\linewidth}{!}{\begin{tabular}{rlrrrr}\toprule
drones & test & plain & DR & measured & random \\\midrule
2 & measured & 100.0 & 100.0 & 100.0 & 100.0 \\
2 & library & 99.0 & 99.5 & 98.5 & 99.5 \\
8 & measured & 99.9 & 100.0 & 100.0 & 100.0 \\
8 & library & 64.4 & 74.5 & 64.4 & 67.4 \\
12 & measured & 97.7 & 97.2 & 99.7 & 99.8 \\
12 & library & 58.2 & 53.2 & 51.2 & 53.1 \\
16 & measured & 98.8 & 98.8 & 99.9 & 100.0 \\
16 & library & 58.8 & 58.9 & 61.9 & 55.6 \\
\bottomrule\end{tabular}}
\end{table}

\begin{table}[t]\centering\small
\caption{Gaps in two more measures (test minus training simulator), plain training, 5 seeds: collisions per drone per minute and time to reach within 0.2\,m of the goal (s; a crashed or late drone counts as the full episode).}
\label{tab:measures}
\resizebox{\linewidth}{!}{\begin{tabular}{lrrrr}\toprule
measure, test & 4 & 8 & 12 & 16 \\\midrule
collisions, none & $+$0.00 & $+$0.09 & $+$0.53 & $+$0.45 \\
collisions, measured & $+$0.00 & $+$0.00 & $+$0.16 & $+$0.10 \\
collisions, library & $+$0.00 & $+$0.23 & $+$0.06 & $+$0.21 \\
\midrule
time to goal, none & $+$0.01 & $+$0.03 & $+$0.26 & $+$0.15 \\
time to goal, measured & $+$0.01 & $+$0.03 & $+$0.14 & $+$0.08 \\
time to goal, library & $+$0.25 & $+$2.36 & $+$2.68 & $+$2.34 \\
\bottomrule\end{tabular}}
\end{table}

\subsection{What the crashes are}
\label{sec:crashes}
For every crash of the plain policies at 16 drones we looked back over the 2\,s before it (Table~\ref{tab:joint}). With no downwash, the crashes at 16 drones mostly follow contact with another drone (\CcNoXVIContact\ of \CcNoXVITotal); the training simulator lets drones pass through each other, so a policy trained there has no reason to keep a body's width clear. Under the measured version there are few crashes of any kind (\CcMeaXVITotal\ at 16 drones over 100 flights), most of them with neither contact nor a strong push. Under the shipped formula most crashes follow a strong push, and in most of those the strongest pusher was a near-level neighbour (\CcLibXVINearlevel\ of \CcLibXVITotal\ at 16 drones), the part of the formula we least expect of real air. \CrashLowSentence\ Replaying each crash on a lone drone with the same commands (Table~\ref{tab:joint}, in brackets) shows which ones needed another drone at all. With the 1.4 drone and no downwash, \RJLowNoXVIOtherAlone\ of the \RJLowNoXVIOther\ crashes with no clear cause happen again alone, and so do \RJLowNoXVIContactAlone\ of the \RJLowNoXVIContact\ that came within the collision distance of another drone, so in those the drone was already failing when it came close: \RJLowNoXVIAlone\ of \RJLowNoXVICrashes\ crashes in all (\RJLowNoXVIAloneShare\%) are manoeuvres the drone could not fly even alone. Under the shipped formula only \RJLibXVIAlone\ of \RJLibXVICrashes\ repeat alone, so those crashes do need the other drones. Of the drones that did not crash, \RJLowNoXVISurvivorsCrashed\ of \RJLowNoXVISurvivors\ crash when replayed alone with the 1.4 drone and \RJLibXVISurvivorsCrashed\ of \RJLibXVISurvivors\ under the shipped formula, so a replay by itself does not cause crashes. Changing the cut-offs of the sorting moves its shares but keeps the picture: across 27 settings (contact within 0.10 to 0.20\,m, a push of 0.1 to 0.5 drone weights, near-level under 3 to 10\,cm), the near-level share of the shipped formula's crashes at 16 drones stays between \RCutLibNearlevelLo\ and \RCutLibNearlevelHi\%, and the contact share with no downwash between \RCutNoContactLo\ and \RCutNoContactHi\%.

\begin{table}[t]\centering\small
\caption{Crashes at 16 drones (5 seeds, 20 layouts each) by cause, and how many happen again when the crashed drone's own commands are replayed on a lone drone (in brackets). Contact: another drone within 0.15\,m in the 2\,s before; push: no contact and at least 0.25 drone weights from above, from overhead or from a near-level drone (under 5\,cm higher and over 15\,cm away); other: neither. Last column: drones that did not crash and crashed when replayed alone.}
\label{tab:joint}
\resizebox{\linewidth}{!}{\begin{tabular}{lrrrrrr}\toprule
test & crashes (alone) & contact & overhead & near-level & other & survivors \\\midrule
none & 43 (17) & 27 (1) & 0 (0) & 0 (0) & 16 (16) & 0 of 1557 \\
measured & 20 (16) & 4 (0) & 1 (1) & 0 (0) & 15 (15) & 0 of 1580 \\
library, as shipped & 547 (5) & 19 (0) & 141 (3) & 317 (0) & 70 (2) & 1 of 1053 \\
thrust 1.4, none & 190 (132) & 84 (30) & 0 (0) & 0 (0) & 106 (102) & 0 of 1410 \\
thrust 1.4, measured & 270 (100) & 104 (18) & 70 (19) & 6 (1) & 90 (62) & 11 of 1330 \\
\bottomrule\end{tabular}}
\end{table}

\subsection{Smaller policies and other tasks}
\label{sec:more}
\paragraph{Smaller policies.} Rounding the trained actor to 8 or 4 bits, which shrinks it from 71\,kB to 20 and 11\,kB, left the gap within 4 points of the full-precision policy's under both the measured and the library downwash (Table~\ref{tab:quant}, Appendix~\ref{app:quant}); under the measured version it stayed within a point of zero at 2, 8 and 16 drones. Rounding to three levels (ternary, 7\,kB) after training was safe up to 8 drones but not at 16, where the rounded policy already failed in the training simulator (\QTernTrainXVI\% success there, against 100\% before rounding). Training with ternary weights from the start avoided this: \QTernAwareTrainXVI\% in the training simulator at 16 drones and a gap of \QTernAwareMeaXVI\ points under the measured downwash. A policy small enough for a drone's microcontroller therefore does not change the size picture, provided it is trained with its rounding.

\paragraph{Other tasks.} Holding a formation (4 to 16 drones) and flying past three solid pillars (4 and 8 drones) both kept a small gap under the measured downwash, at most a point, and lost more under the library formula (formation \TaskFormationLibXVI\% success at 16 drones; obstacles \TaskObstaclesLibVIII\% at 8; Table~\ref{tab:tasks}). In a two-drone chase against a scripted evader, the pursuer caught it in every flight under the measured downwash but crashed in \TaskChaseMeaII\% of flights, against \TaskChaseNoII\% with no downwash and \TaskChaseLibII\% under the library formula. With only two drones this gap is not about swarm size; the training simulator has no contact, and in an earlier analysis of the no-downwash flights about four in ten pursuer crashes followed a touch.

\section{Discussion and limitations}
\label{sec:discussion}

\paragraph{Lessons for size studies.} Three choices in the simulator decide whether the gap grows with swarm size, and each can be checked before a study is run. A downwash model should be compared with measurements close to the drone, not only along one flight, because that is where the shipped formula's effect comes from. The simulated drone's thrust margin and its controller's motor rule should be matched to the real drone, because a crowd makes a policy dodge harder, and a drone near its thrust limit loses control doing it unless its motors keep balance first. And crowding should be held fixed or reported, because on a fixed arena size and crowding move together.

\paragraph{What it does not say.} No drone was flown. The test simulator stands in for the real world, and our downwash versions are rescalings of the library's formula to two published measurements~\cite{shi2020neuralswarm,kiran2025downwash}; their shape away from those points, and their behaviour when drones cross at speed, are the library's and are untested, and Gielis et al.~\cite{gielis2023aggregate} show that summing pairwise pushes can misjudge the total in a dense group. Real downwash also varies with airspeed and thrust. A real swarm may show a gap that grows with size through effects neither simulator has, such as radio delays, motion-capture dropouts or battery sag. The policies send velocity commands through a PID controller rather than motor commands as in~\cite{batra2021decentralized,huang2024collision}, and with velocity commands a steady push makes a drone drift down rather than hold its height (Appendix~\ref{app:crashes}); thrust-level policies may be more sensitive to unmodelled forces. Our point-mass training simulator cannot represent the controller tipping a drone over, so our faster task failed at every size for that reason alone.

\paragraph{Statistics.} Every swap result uses 5 seeds per size, each scored on 20 layouts; the formation, obstacle and chase tasks and the smaller policies use 3. Several cells sit at exactly zero, meaning that no drone failed in any layout flown; an interval cannot be wider than that.

\paragraph{Next steps.} The direct test is a real one: the same policy flown at 2, 4, 8 and 12 real drones with crowding held fixed, which needs no more drones than published work already used~\cite{riviere2020glas}. Our results suggest measuring two things first, the push on a drone hovering 5 to 20\,cm under another and the drone's spare thrust, because those decide what a simulator predicts.

\section{Conclusion}
Whether a learned swarm's transfer gap grows with its size depends, in our simulator-to-simulator study, on three things the simulator gets right or wrong: the downwash push at small height gaps, how the controller shares out thrust when the motors run out, and how many drones meet at once. A size study that checks those three can tell a real scaling effect from a modelling artefact; one that does not may report either.

\bibliographystyle{unsrtnat}
\bibliography{refs}

\appendix
\section{Single flights and the hover-under check}
\label{app:crashes}
Under the shipped formula, single flights are not exactly repeatable between processes: when the same 20 layouts were flown twice, 7 ended differently, while the mean share of drones crashed moved only from 35.0\% to 34.9\%. We therefore report means over layouts and seeds, never single flights.

To compare the downwash versions with the measurements directly, we told one drone to hover 30\,cm under another for 3\,s in the test simulator. Under the shipped formula the lower drone is driven from 1.0\,m to \HoverLibThirty\,m; under the measured version it drifts down to \HoverMeaThirty\,m. Part of that drift is our interface: the policy sends velocity commands, so the controller holds the commanded vertical speed rather than a height, and a steady push makes the drone sink slowly instead of being corrected. Real Crazyflies have hovered in this arrangement~\cite{shi2020neuralswarm}.

\section{Smaller policies}
\label{app:quant}
\begin{table}[H]\centering\small
\caption{Smaller actors on the swap task, seeds 0 to 2: success in the training simulator, and success gap (points) under the measured and the library downwash. int8, int4 and ternary round a trained full-precision actor; ternary-aware trains with ternary weights from the start. Stored actor size in kB.}
\label{tab:quant}
\begin{tabular}{lrrrrr}\toprule
actor & kB & drones & train (\%) & measured & library \\\midrule
full & 71.4 & 2 & 100.0 & 0.0 & $-$0.8 \\
full & 71.4 & 8 & 100.0 & $-$0.2 & $-$34.2 \\
full & 71.4 & 16 & 100.0 & 0.0 & $-$41.5 \\
int8 & 20.1 & 2 & 100.0 & 0.0 & 0.0 \\
int8 & 20.1 & 8 & 100.0 & $-$0.2 & $-$35.4 \\
int8 & 20.1 & 16 & 100.0 & 0.0 & $-$39.4 \\
int4 & 11.4 & 2 & 100.0 & 0.0 & $-$1.7 \\
int4 & 11.4 & 8 & 100.0 & $-$0.2 & $-$30.8 \\
int4 & 11.4 & 16 & 100.0 & 0.0 & $-$42.7 \\
ternary & 7.0 & 2 & 100.0 & 0.0 & $-$0.8 \\
ternary & 7.0 & 8 & 100.0 & $-$0.6 & $-$40.6 \\
ternary & 7.0 & 16 & 80.7 & $+$5.9 & $-$43.1 \\
ternary-aware & 7.0 & 2 & 100.0 & 0.0 & $-$0.8 \\
ternary-aware & 7.0 & 8 & 100.0 & 0.0 & $-$27.1 \\
ternary-aware & 7.0 & 16 & 100.0 & $-$2.2 & $-$35.4 \\
\bottomrule\end{tabular}
\end{table}

\section{Three more tasks}
\label{app:tasks}
\begin{table}[H]\centering\small
\caption{Three more tasks, seeds 0 to 2, 20 layouts each: share (\%) in the training simulator and in the test simulator under each downwash version. Formation and obstacles: success. Chase: share of flights in which the pursuer crashed (it caught the evader in nearly every flight).}
\label{tab:tasks}
\begin{tabular}{lrrrrrr}\toprule
task & drones & train & none & capped & meas. & library \\\midrule
formation & 4 & 100.0 & 100.0 & 100.0 & 100.0 & 96.7 \\
formation & 8 & 100.0 & 99.6 & 100.0 & 99.8 & 97.3 \\
formation & 16 & 100.0 & 98.9 & 99.5 & 99.0 & 95.5 \\
obstacles & 4 & 100.0 & 99.2 & 100.0 & 100.0 & 100.0 \\
obstacles & 8 & 100.0 & 100.0 & 100.0 & 100.0 & 88.7 \\
chase & 2 & 0.0 & 31.7 & 31.7 & 21.7 & 78.3 \\
\bottomrule\end{tabular}
\end{table}

\section{Reproducing this paper}
\label{app:repro}
All code, run scripts and the analysis that produces every table, figure and number in this paper will be released with it; \texttt{check\_hover\_under.py} reproduces the hover-under check. The \NTrainings\ trainings behind this paper took \TrainCoreHours\ core-hours in total (about \TrainMinutesEach\ minutes each on one core of a 2.1\,GHz cloud processor, no GPU); we ran four at a time. Everything runs in float32 on a processor, with PyTorch~2.2.2 and pybullet~3.2.7.

\end{document}